\documentclass[10pt,reqno,twocolumn]{amsart}

\usepackage[T1]{fontenc}
\usepackage[utf8]{inputenc}
\usepackage{lmodern}

\usepackage{graphicx}
\usepackage{indentfirst}
\usepackage{amssymb,amsthm,amsmath}
\usepackage[table]{xcolor}

\usepackage{booktabs}
\usepackage{multirow}
\usepackage{tabularx}
\usepackage{adjustbox}
\usepackage{caption}

\renewcommand{\arraystretch}{1.15}

\usepackage{microtype}
\usepackage{placeins}

\usepackage{titlesec}

\titleformat{\section}
  {\normalfont\Large\bfseries}
  {\thesection}
  {0.5em}
  {}

\titlespacing*{\section}
  {0pt}{1.5ex}{0.8ex}

\titleformat{\subsection}[hang]
  {\normalfont\normalsize\bfseries}
  {\thesubsection.}
  {0.5em}
  {}

\titlespacing*{\subsection}
  {0pt}{1ex}{0.3ex}

\usepackage{hyperref}

\hypersetup{
  pdftitle={Source-Supervised Reranking for EEG-to-Image Retrieval in Unseen Subjects},
  pdfauthor={Yusuke Ohta, Kazuhiro Hotta}
}

\hypersetup{
  colorlinks=true,
  linkcolor=black,
  filecolor=black,
  urlcolor=black,
  citecolor=black
}

\usepackage{etoolbox}

\makeatletter
\patchcmd{\@settitle}
  {\uppercasenonmath\@title}
  {}{}{}

\patchcmd{\@setauthors}
  {\MakeUppercase}
  {}{}{}
\makeatother

\title{Source-Supervised Reranking for EEG-to-Image Retrieval in Unseen Subjects}

\author{Yusuke Ohta, Kazuhiro Hotta}

\date{}

\begin{document}

\twocolumn[
\begin{@twocolumnfalse}
\maketitle
\end{@twocolumnfalse}
]

\begin{center} 
{\bfseries Abstract} 
\end{center} 
\noindent 

Cross-subject EEG-to-image retrieval, a visual decoding task that aims to identify viewed objects from electroencephalography (EEG) signals, faces challenges in generalizing to unseen subjects due to differences in signal distributions across subjects and hubness, a phenomenon in which certain images are disproportionately retrieved at high ranks for many EEG queries.
Furthermore, Cross-domain Similarity Local Scaling (CSLS), a similarity correction method, relies on a single retrieval score and therefore cannot fully exploit multiple ranking signals associated with candidate images.
To address these limitations, we propose a reranking method that employs a learning-to-rank model (hereafter referred to as the Ranker) trained in a supervised manner using only source subjects to rerank candidate images for unseen target subjects.
In the proposed method, after aligning target-subject EEG features with the image-gallery feature space through SCORE-based orthogonal transformation, the Ranker integrates retrieval scores and ranking information obtained from multiple retrieval methods to rerank candidate images.
We further investigate its combination with Test-Time Adaptation (TTA) without using target labels.
Experimental results show that the proposed method improves Top-1 retrieval accuracy from 46.60\% to 58.20\% (+11.60 percentage points) and Top-5 retrieval accuracy from 79.28\% to 82.73\% (+3.45 percentage points), compared with the conventional method using SCORE and CSLS.
The proposed method also outperforms reranking with a Ranker trained using only CSLS scores, which achieves a Top-1 retrieval accuracy of 46.63\%, demonstrating the effectiveness of integrating multiple retrieval scores and ranking information.

\section{Introduction}

EEG-to-image retrieval is a task that aims to retrieve images corresponding to visual stimuli based on brain activity recorded using electroencephalography (EEG).
Decoding visual information from EEG signals has the potential to contribute to understanding visual content from brain activity and to applications in brain-computer interfaces.
In recent years, methods that map EEG and image features into a shared feature space and retrieve corresponding images based on their similarity have been investigated \cite{song2024decoding,li2024visual}.

However, EEG signals exhibit substantial inter-subject variability, and previous studies have reported that even EEG features recorded in response to the same visual stimulus may differ across subjects in terms of their distributions in the feature space and their relationships with image features \cite{cui2026score,huang2026sattc}.
Consequently, when a model trained on source subjects is applied to unseen target subjects who were not included in training, discrepancies between the training and test feature distributions can lead to degraded retrieval performance \cite{cui2026score,huang2026sattc}.

In EEG-to-image retrieval, the similarity between EEG features and candidate image features is typically computed, and images are ranked according to their similarity scores.
However, nearest-neighbor retrieval in high-dimensional feature spaces is known to suffer from hubness, a phenomenon in which certain candidates are repeatedly selected as nearest neighbors for many queries \cite{radovanovic2010hubness}.
This issue has also been reported in cross-subject EEG-to-image retrieval, where hubness can distort the similarity structure and destabilize Top-$k$ retrieval rankings \cite{huang2026sattc}.
One approach to mitigating hubness is Cross-domain Similarity Local Scaling (CSLS) \cite{conneau2017word}, which adjusts the original similarity score using the average similarities within the local neighborhoods of both queries and candidate images.

However, CSLS corrects the similarity between each query and candidate image based on local neighborhood information rather than learning to integrate scores and ranking information obtained from multiple retrieval methods.
Therefore, similarity correction alone may be insufficient to improve retrieval rankings for unseen subjects.

After applying methods such as Subject Coordinate Recovery (SCORE) \cite{cui2026score}, which realign the EEG feature space of unseen subjects with the image feature space through orthogonal transformations, the correct image is more likely to be included among the top-ranked candidates.
However, as also pointed out in SATTC \cite{huang2026sattc}, hubness can cause certain candidate images to dominate the highest ranks across many queries, making it difficult to consistently retrieve the correct image at the top rank (Top-1).
Therefore, rather than relearning the feature space of unseen subjects without labels, we hypothesize that Top-1 retrieval accuracy can be effectively improved by reconstructing the rankings within the top-ranked candidate set after feature-space realignment through orthogonal transformations.
Furthermore, methods relying on a single retrieval score are susceptible to variations in similarity scales and residual noise for unseen subjects.
To address this limitation, we hypothesize that integrating relative relationships within the candidate set, such as score margins from multiple retrieval methods and agreement in rankings across retrieval methods, can enable the learning of a more robust ranking rule that is less sensitive to fluctuations in individual scores.

Based on this idea, we adopt a listwise learning-to-rank framework \cite{cao2007learning}, which optimizes rankings by considering the relative relationships among candidates within the entire candidate set rather than evaluating each candidate image independently.
We develop a reranking model that integrates scores and ranking information obtained from multiple retrieval methods, referred to as the Listwise Ranker.
By training the Listwise Ranker using only data from source subjects and directly applying it to unseen target subjects, we aim to improve cross-subject EEG-to-image retrieval performance without using ground-truth labels from target subjects.

We evaluate the effectiveness of the proposed method through experiments on cross-subject EEG-to-image retrieval.
Compared with the conventional method based on SCORE \cite{cui2026score} and CSLS \cite{conneau2017word}, the proposed method improves Top-1 retrieval accuracy from 46.60\% to 58.20\%, an increase of 11.60 percentage points, and Top-5 retrieval accuracy from 79.28\% to 82.73\%, an increase of 3.45 percentage points.
Furthermore, the proposed method outperforms a Ranker trained using only CSLS scores, which achieves a Top-1 retrieval accuracy of 46.63\%, by 11.57 percentage points.
While the CSLS-only Ranker provides limited improvement for unseen subjects, the proposed method learns to integrate relative retrieval structures from source subjects, including ranking agreement across multiple retrieval methods and query-level statistics combined with score and rank information.
These results suggest that the proposed method can learn ranking rules that are less sensitive to variations in individual retrieval scores and can be transferred to unseen target subjects after orthogonal feature-space realignment.

The main contributions of this study are summarized as follows:

\begin{itemize}
    \item \textbf{A source-supervised reranking framework:}
    We propose a Listwise Ranker trained exclusively on source subjects without using any ground-truth labels from unseen target subjects.
    We demonstrate that the learned reranking rules can also improve retrieval performance for unseen subjects.

    \item \textbf{Integration of multiple retrieval features obtained during feature-space realignment:}
    Without introducing additional visual supervision or retrieval pathways, we integrate similarity scores, CSLS scores, ranking information, and candidate stability information associated with SCORE-based orthogonal feature-space realignment.
    This enables the proposed method to address the limitations of single-score correction methods such as CSLS and fixed reranking rules.

    \item \textbf{Improved ranking of correct images within top-ranked candidates:}
    In cross-subject EEG-to-image retrieval experiments, the proposed method improves Top-5 retrieval accuracy from 79.28\% to 82.73\% (+3.45 percentage points).
    Furthermore, by promoting correct images already included among the top-ranked candidates to the highest rank, Top-1 retrieval accuracy increases substantially from 46.60\% to 58.20\% (+11.60 percentage points), reducing the gap between Top-1 and Top-5 retrieval accuracy.
\end{itemize}

The remainder of this paper is organized as follows.
Section 2 reviews related work on EEG-based image retrieval, inter-subject distribution differences, and retrieval reranking.
Section 3 describes the training procedure of the Ranker using only source subjects and the reranking process for unseen target subjects.
Section 4 presents the experimental settings, evaluation metrics, baseline methods, experimental results, and discussion.
Finally, Section 5 concludes the paper and discusses future research directions.

\section{Related Work}

\subsection{EEG-to-Image Retrieval}

EEG-to-image retrieval aims to retrieve corresponding images by mapping EEG signals and image features into a shared feature space and computing their similarity.
NICE \cite{song2024decoding} aligns EEG and image features through contrastive learning, enabling zero-shot image retrieval.
ATM \cite{li2024visual} maps EEG features into the CLIP feature space and demonstrates applications to image retrieval and reconstruction.
These studies have established a framework for EEG-to-image retrieval based on shared feature representations.

By learning the correspondence between EEG signals and images in a shared feature space, these methods achieve high retrieval performance \cite{song2024decoding,li2024visual}.
However, previous studies have reported that the positions of EEG feature vectors in the feature space and the orientations of feature axes representing visual concepts can vary across subjects.
Consequently, when these models are applied to unseen subjects who were not included in training, the alignment between EEG and image features may deteriorate, leading to reduced retrieval performance \cite{cui2026score,huang2026sattc}.

\subsection{Cross-Subject EEG-to-Image Retrieval}

In cross-subject EEG-to-image retrieval, a model trained using data from multiple source subjects is applied to unseen target subjects who were not included in training.
EEG representations exhibit substantial inter-subject variability, and differences in their feature distributions and coordinate structures can degrade retrieval performance when models are applied to unseen subjects \cite{cui2026score,huang2026sattc,jiang2026subject}.
Subject-Aware Multi-Granularity Alignment (SAMGA) \cite{jiang2026subject} focuses on the observation that the appropriate granularity of visual features varies across subjects and improves cross-subject EEG-to-image retrieval by integrating visual features from multiple layers.
Subject Coordinate Recovery (SCORE) \cite{cui2026score}, built upon SAMGA \cite{jiang2026subject}, addresses coordinate misalignment in the feature space when the model is applied to unseen subjects.
SCORE assumes that the relative relationships among visual concepts are preserved across subjects, while the orientations of the feature-space bases, corresponding to rotations of the coordinate axes, may differ.
It selects reliable landmarks from the correspondence between EEG features of target subjects and candidate images and estimates an orthogonal transformation based on these correspondences to realign EEG features with the image feature space.

SCORE addresses inter-subject feature-space misalignment by applying an orthogonal transformation to EEG features from unseen target subjects, aligning them with the feature space of the image gallery.
Although this process establishes a feature space suitable for image retrieval, ranking images based on their similarity scores does not necessarily place the correct image at the highest rank.
In particular, even when the correct image is included among the retrieved candidates, it may be ranked below other images if the differences in similarity scores are small.
Therefore, rather than modifying the feature extractor, our study focuses on improving the rankings within the candidate image set generated by SCORE.
Specifically, we integrate similarity scores and ranking information obtained from multiple retrieval methods for each candidate image and use a Ranker trained on source subjects to determine the rankings within the candidate set.
Our objective is to promote correct images to higher ranks while preserving the candidate retrieval process based on SCORE.

\subsection{Retrieval Score Correction and Reranking}

Even when EEG and image features are mapped into a shared feature space, nearest-neighbor retrieval based on cosine similarity can suffer from hubness, where certain candidate images frequently appear at high ranks for many EEG queries.
In cross-subject retrieval, changes in similarity distributions when applying a model to unseen subjects may further amplify hubness, potentially reducing Top-1 and Top-5 retrieval accuracy.
Cross-domain Similarity Local Scaling (CSLS) \cite{conneau2017word} addresses this issue by adjusting the original similarity scores using the average similarities in the local neighborhoods of both queries and candidate images.
By penalizing candidate images that exhibit high similarity to many queries, CSLS reduces the tendency of hub candidates to dominate the top retrieval ranks.
SCORE \cite{cui2026score} also employs hubness-aware matching when selecting landmarks for orthogonal feature-space realignment of target subjects.

In cross-subject EEG-to-image retrieval, previous studies have investigated correcting retrieval scores and neighborhood relationships among candidates to address inter-subject feature distribution differences and hubness.
For example, CSLS adjusts similarity scores based on the average similarities in the local neighborhoods of queries and candidate images \cite{conneau2017word}.
SATTC \cite{huang2026sattc} calibrates retrieval scores at test time using mutual neighborhood relationships, bidirectional ranking information, and candidate occurrence frequencies.
These methods address hubness and distribution shifts by exploiting neighborhood density and retrieval structure.
However, their use of retrieval information differs from our approach, which learns to integrate multiple retrieval signals using ground-truth labels from source subjects.
Specifically, we learn the contributions of different retrieval signals from the correspondence between retrieval results and correct images for source subjects and apply the learned relationships to rank candidate images for unseen target subjects.

Both CSLS and SATTC correct retrieval scores or rankings by considering hubness and inter-subject distribution differences.
However, CSLS determines rankings based on a single corrected similarity score, making it difficult to jointly exploit multiple types of information associated with candidate images.
Although SATTC incorporates multiple retrieval signals, their integration is based on manually designed, fixed rules rather than directly learning the contributions and relationships of these signals from labeled source-subject data.

Other studies have explored the use of multiple sources of visual information.
DTHA \cite{wu2026complementarity} learns EEG representations using information obtained from different visual teachers and fuses the similarity scores of individual branches.
CORTIVA \cite{wang2026cortiva} introduces multiple retrieval pathways corresponding to different visual teachers and integrates candidate scores obtained from these pathways.
In contrast, our approach does not introduce additional visual teachers or independent retrieval pathways.
Instead, it integrates multiple retrieval signals derived from SCORE-aligned features using a source-supervised Ranker.

Our study adopts the retrieval framework of SCORE \cite{cui2026score}, which is built upon SAMGA \cite{jiang2026subject}, without introducing additional visual teachers or independent retrieval pathways.
After SCORE-based orthogonal feature-space realignment,
we integrate query-level score statistics from multiple retrieval methods, ranking agreement across retrieval methods, and candidate-level normalized scores and ranking information.
We hypothesize that these retrieval signals contain ranking cues that can generalize across subjects.
Accordingly, we train a Ranker exclusively using ground-truth data from source subjects to learn the relationships between these retrieval signals and correct images.
The trained Ranker is then applied to candidate sets generated for unseen target subjects, without requiring target-subject ground-truth labels or additional encoder training.

The key distinction of our study is that we do not propose a new orthogonal feature-space realignment method or introduce additional visual teachers.
Instead, we learn ranking rules from source subjects to prioritize reliable candidates after orthogonal feature-space realignment, aiming to improve Top-1 and Top-5 retrieval accuracy in cross-subject EEG-to-image retrieval.

\section{Proposed Method}

\subsection{Overview of the Proposed Method}

\begin{figure*}[t]
  \centering
  \includegraphics[width=0.98\textwidth]{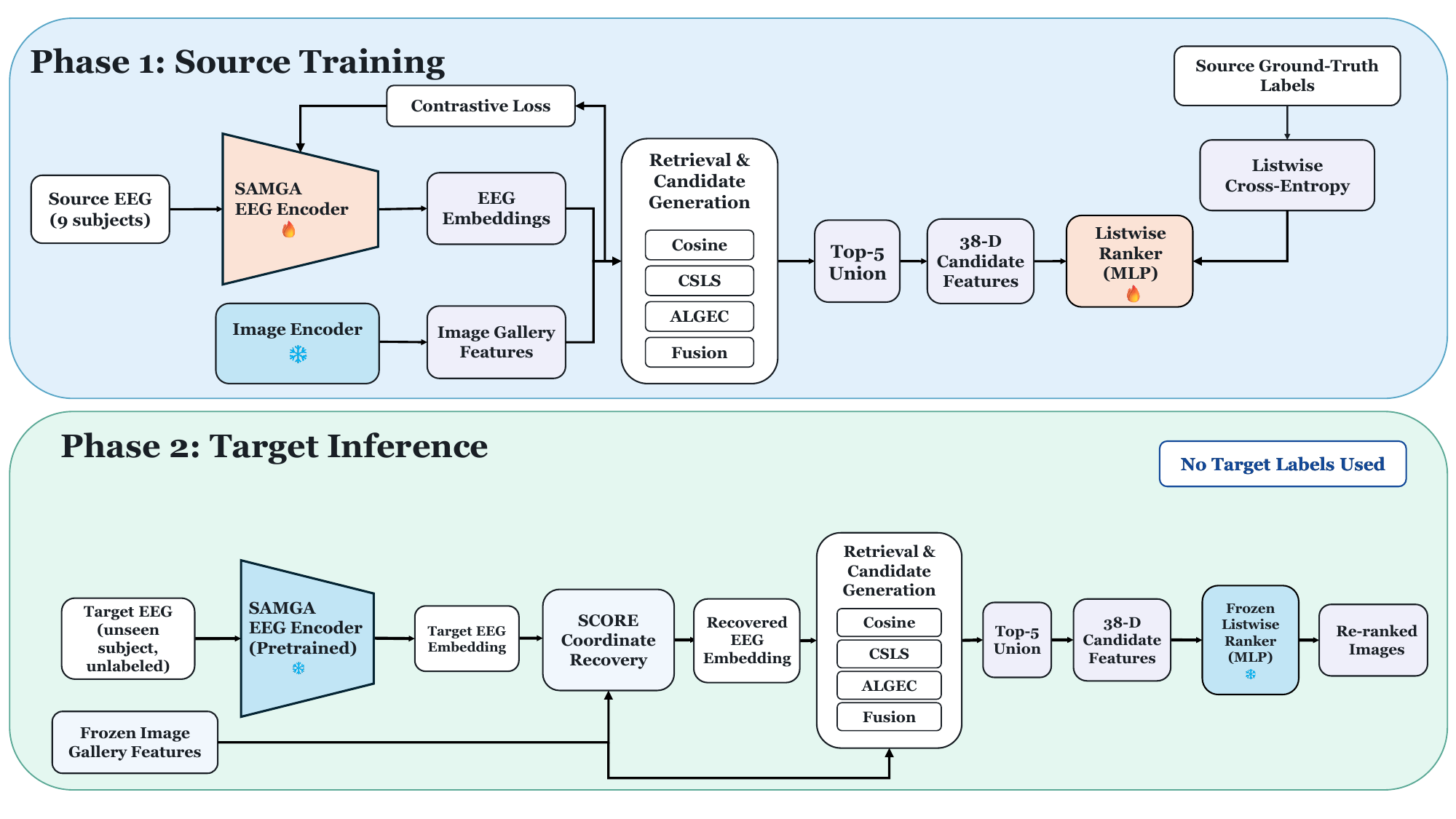}
  \caption{Overview of the proposed method.}
  \label{fig:Ranker_Phase}
\end{figure*}

In this study, we employ four retrieval scores, namely Cosine, CSLS, Adaptive Local-Global Entropy-Calibrated Dual Softmax (ALGEC), and CSLS-ALGEC Fusion (Fusion), for candidate image retrieval and the construction of input features for the Ranker.
These scores evaluate candidate images from different perspectives.
Cosine represents the basic similarity between EEG and image features, while CSLS performs similarity correction based on local neighborhoods.
ALGEC provides adaptive correction by considering query confidence and image-side density.
Fusion combines CSLS and ALGEC scores using fixed weights.
From the information obtained through these retrieval methods, we select 22 dimensions of query-level statistics and 16 dimensions of candidate-level score and ranking information, resulting in a total of 38 input features for the Ranker.
We refer to this 38-dimensional configuration as RK-38 throughout this paper.
By integrating these features, we aim to learn relationships among candidate images that are difficult to capture using a single retrieval score.

An overview of the proposed method is illustrated in Fig.~\ref{fig:Ranker_Phase}.
The proposed method consists of two stages: a training stage using source subjects and an inference stage for unseen target subjects.
During training, the EEG-to-image retrieval base model and the Ranker are trained using data from source subjects.
During inference, because the feature space of unseen target subjects may exhibit misalignment, we first apply an orthogonal transformation based on SCORE \cite{cui2026score} to realign EEG features with the image feature space.
The trained Ranker then integrates scores and ranking information obtained from multiple retrieval methods to rerank candidate images.
No target-subject data are used to train the Ranker, and no ground-truth labels from target subjects are used during inference.
As an additional experimental condition, we also investigate the effect of applying unlabeled Test-Time Adaptation (TTA) before feature-space realignment.

\begin{table*}[t]
\centering
\caption{Input features used in the proposed RK-38 method.}
\label{tab:ranker_features}
\vspace{2mm}
\small
\setlength{\tabcolsep}{6pt}
\renewcommand{\arraystretch}{1.15}
\begin{tabularx}{\textwidth}{l >{\raggedright\arraybackslash}X c}
\toprule
Feature Group & Description & Dimensions \\
\midrule
Query-level features &
Query-level retrieval statistics from Cosine, CSLS, and ALGEC;
Top-1 agreement and Top-5 set Jaccard similarity across retrieval methods;
additional ALGEC-related query statistics
& 22 \\
\addlinespace[3pt]
Candidate score and rank features &
Normalized candidate scores, candidate ranks, reciprocal ranks,
and Top-5 inclusion indicators from ALGEC, Fusion, CSLS, and Cosine
& 16 \\
\midrule
Total & & 38 \\
\bottomrule
\end{tabularx}
\end{table*}

\subsection{Source Training}

We train a base model using data from source subjects to map EEG and image features into a shared feature space.
In this study, we adopt SAMGA \cite{jiang2026subject} as the base model and perform contrastive learning to align EEG features with their corresponding image features.
Using the trained base model, we extract EEG and image features from source subjects and generate candidate image sets based on the resulting retrieval outputs.
We then train a Ranker using the ground-truth images of source subjects as supervision.
For each candidate image, the Ranker takes a 38-dimensional feature vector (Table~\ref{tab:ranker_features}) as input and outputs a score representing its ranking priority.
Specifically, the Ranker parameters are optimized so that the correct image receives a higher score than incorrect candidates and is ranked first within the candidate set.
The four retrieval scores, Cosine, CSLS, ALGEC, and Fusion, are used to generate candidate image sets and construct the 38-dimensional feature vectors.
The definitions of these scores are presented below.

\subsection{Cosine and CSLS Scores}

Let $\mathbf{e}_q$ denote the feature vector of EEG query $q$, and let $\mathbf{v}_j$ denote the feature vector of gallery image $j$.
The Cosine score is defined as the inner product of the L2-normalized feature vectors:

\[
s_{\mathrm{cos}}(q,j)
=
\frac{\mathbf{e}_q^\top\mathbf{v}_j}
{\|\mathbf{e}_q\|_2\|\mathbf{v}_j\|_2}
\tag{1}
\]

CSLS corrects the Cosine score using the average similarities within the local neighborhoods of both queries and images \cite{conneau2017word}.
The CSLS score is defined as follows:

\[
s_{\mathrm{CSLS}}(q,j)
=
2s_{\mathrm{cos}}(q,j)-r_q-r_j
\tag{2}
\]

Here, $r_q$ denotes the arithmetic mean of the Cosine similarities between query $q$ and its top-$k$ most similar gallery images, while $r_j$ denotes the arithmetic mean of the Cosine similarities between image $j$ and its top-$k$ most similar EEG queries.
In our experiments, the neighborhood size is set to $k=10$ for both terms.
Thus, CSLS accounts for the local densities on both the query and image sides using the similarities of their nearest neighbors.
This correction penalizes hub images that repeatedly exhibit high similarity to many different EEG queries, thereby reducing the concentration of specific images at the top of retrieval rankings \cite{conneau2017word}.

\subsection{ALGEC Score}

We next describe the computation of the Adaptive Local-Global Entropy-Calibrated Dual Softmax (ALGEC) score.
Conventional Dual-Softmax \cite{cheng2022improving} uses bidirectional probability information to adjust cross-modal similarity scores.
However, it does not explicitly use entropy-based query confidence weighting or adaptive image-side neighborhood estimation.
To address this limitation, ALGEC quantifies the concentration of query-side similarity distributions and the spread of image-side similarity distributions using normalized entropy, enabling query-specific weighting and adaptive image-side density correction.
Normalized entropy allows the spread of these distributions to be evaluated within $[0,1]$, independently of the number of queries or gallery images.

First, to avoid excessively flat probability distributions when directly applying softmax to Cosine similarities bounded within $[-1,1]$, we introduce a temperature parameter $\tau=0.07$ and use the scaled similarity $u_{qj}$.
The value $\tau=0.07$ is adopted as a fixed parameter in this study, referring to the initial temperature parameter used in CLIP contrastive learning \cite{radford2021learning}.
Let $N$ and $M$ denote the numbers of EEG queries and gallery images, respectively.
The conditional probability $p(j\mid q)$ from query $q$ to image $j$ and the conditional probability $p(q\mid j)$ from image $j$ to query $q$ are defined as follows.
The normalized entropies $H_q$ and $H_j$ are then computed from these probability distributions:

\[
\begin{aligned}
u_{qj}&=\frac{s_{\mathrm{cos}}(q,j)}{\tau},\\
p(j\mid q)&=
\frac{\exp(u_{qj})}{\sum_{j'=1}^{M}\exp(u_{qj'})},\\
p(q\mid j)&=
\frac{\exp(u_{qj})}{\sum_{q'=1}^{N}\exp(u_{q'j})},\\
H_q&=-\frac{1}{\log M}
\sum_{j=1}^{M}p(j\mid q)\log p(j\mid q),\\
H_j&=-\frac{1}{\log N}
\sum_{q=1}^{N}p(q\mid j)\log p(q\mid j).
\end{aligned}
\tag{3}
\]

Here, $H_q$ represents the extent to which the similarity distribution of query $q$ is spread across gallery images.
A smaller value indicates that the similarity distribution is concentrated on a small number of images, whereas a larger value indicates that it is distributed across many images.
ALGEC assumes that queries whose similarities are concentrated on fewer images are more discriminative and assigns them greater importance in image-side density estimation.
Accordingly, the query confidence weight $w_q$ is defined as $w_q=\max(1-H_q,\epsilon)$, so that lower entropy corresponds to a larger weight.
Here, $\epsilon$ is a numerical lower bound introduced to prevent divergence in subsequent logarithmic computations, and is set to $10^{-8}$ in our implementation.

In contrast, $H_j$ represents the extent to which the similarity distribution of image $j$ is spread across EEG queries.
Images that respond broadly to many queries are more likely to appear at high ranks in retrieval results.
Therefore, ALGEC applies stronger density correction to images with more widely distributed similarities.
To achieve this, we define an image-specific penalty coefficient $\lambda_j$, referred to as the hub coefficient, as $\lambda_j=1+H_j$.
This formulation preserves a baseline density correction coefficient of 1 while adaptively adjusting the penalty strength for each image.
As $H_j$ increases, $\lambda_j$ also increases, resulting in a stronger penalty for image-side density.

Furthermore, because the spread of similarity distributions varies across images, a fixed neighborhood size may not always be appropriate for density estimation.
We therefore adaptively determine the number of neighboring queries $k_j$ according to the entropy of each image.
A smaller neighborhood is used for images whose similarities are concentrated on a few queries, while a larger neighborhood is used for images whose similarities are distributed across many queries.
The neighborhood size is defined as follows:

\[
k_j=
\min\left(
N,\max\left(1,\operatorname{round}(N^{H_j})\right)
\right)
\tag{4}
\]

The function $N^{H_j}$ takes the value 1 when $H_j=0$ and $N$ when $H_j=1$.
Compared with a linear increase, this formulation tends to maintain smaller neighborhood sizes for low-to-moderate entropy values, thereby preserving locality.
Unlike the fixed neighborhood size $k=10$ used in CSLS, $k_j$ is adaptively determined for each image.

Next, to evaluate the density penalty for each image, we consider both the overall similarity distribution across all queries and the local distribution among highly similar queries.
Specifically, we compute the global density $d_j^{\mathrm{global}}$ and local density $d_j^{\mathrm{local}}$ for image $j$.
To suppress the influence of low-confidence queries, emphasize the contributions of highly similar queries, and express density on the same scale as the original scaled similarity, we employ query confidence weights $w_q$ and the log-mean-exp operation.

The global density is computed over all EEG queries, whereas the local density is computed over the top-$k_j$ EEG queries with the highest weighted similarity $u_{qj}+\log w_q$, corresponding to the logarithm of $w_q\exp(u_{qj})$.
Let $\mathcal{N}_{k_j}(j)$ denote the set of these top-ranked queries.
The two density terms are defined as follows:

\[
\begin{aligned}
d_j^{\mathrm{global}}
&=
\log\left(
\frac{1}{N}\sum_{q=1}^{N}
w_q\exp(u_{qj})
\right),\\
d_j^{\mathrm{local}}
&=
\log\left(
\frac{1}{k_j}
\sum_{q\in\mathcal{N}_{k_j}(j)}
w_q\exp(u_{qj})
\right).
\end{aligned}
\tag{5}
\]

The global density represents the overall similarity tendency of an image across all queries, while the local density focuses on queries that exhibit particularly high similarity to the image.
To adapt density correction according to the spread of the image-specific similarity distribution, we combine the global and local density terms using the normalized image-side entropy $H_j$.
The resulting adaptive density $d_j$ is defined as follows:

\[
d_j =
H_j d_j^{\mathrm{global}}
+
(1-H_j) d_j^{\mathrm{local}}
\tag{6}
\]

With this formulation, a larger $H_j$ increases the contribution of global density, whereas a smaller $H_j$ increases the contribution of local density.
Furthermore, to prevent images with high similarity to many queries from disproportionately appearing at the top of retrieval rankings, we introduce an image-specific penalty based on the hub coefficient $\lambda_j$ and adaptive density $d_j$.
Following the scaling form of CSLS in Eq.~(2), the final ALGEC score is computed by subtracting this penalty from twice the scaled similarity:

\[
s_{\mathrm{ALGEC}}(q,j)
=
2u_{qj}-\lambda_jd_j
\tag{7}
\]

\subsection{Fusion Score}

Finally, we define the Fusion score.
Fusion is obtained by applying query-wise z-score normalization to the CSLS and ALGEC scores and then combining them linearly using fixed weights.
Let $\mu_q(s)$ and $\sigma_q(s)$ denote the mean and standard deviation, respectively, of the scores $s(q,j)$ over all gallery images for query $q$.
The z-score normalization is defined as follows:

\[
z_q(s(q,j))
=
\frac{s(q,j)-\mu_q(s)}
{\max(\sigma_q(s),\epsilon)}
\tag{8}
\]

This normalization aligns the scales of the different retrieval scores for each query.
The Fusion score, which combines the normalized CSLS and ALGEC scores, is defined as follows:

\[
\begin{aligned}
s_{\mathrm{Fusion}}(q,j)
&=
\alpha z_q(s_{\mathrm{CSLS}}(q,j))\\
&\quad +(1-\alpha)
z_q(s_{\mathrm{ALGEC}}(q,j))
\end{aligned}
\tag{9}
\]

Here, $z_q(\cdot)$ denotes z-score normalization using the scores of all gallery images for query $q$.
In this study, we fix the fusion weight at $\alpha=0.5$ to equally combine information from CSLS, which uses a fixed neighborhood size, and ALGEC, which performs adaptive density correction.

\subsection{Ranker Input Features}

In the proposed method, a 38-dimensional feature vector is constructed for each candidate image using information obtained from four retrieval methods: ALGEC, Fusion, CSLS, and Cosine.
The feature composition is summarized in Table~\ref{tab:ranker_features}.
The input features consist of 22 dimensions of query-level features and 16 dimensions of candidate-level score and ranking features.

The query-level features include statistics derived from the retrieval score distributions of Cosine, CSLS, and ALGEC.
In addition, we incorporate agreement among the Top-1 candidates across retrieval methods, Jaccard similarity coefficients representing the overlap between Top-5 candidate sets, and query-related statistics obtained during ALGEC computation.
These features characterize the retrieval results for each query and the degree of agreement among different retrieval methods.
For the candidate-level features, we use four types of information from each of the four retrieval methods, ALGEC, Fusion, CSLS, and Cosine: normalized candidate scores, candidate ranks, reciprocal ranks, and Top-5 inclusion indicators.
Since four features are extracted from each of the four retrieval methods, the candidate-level features comprise 16 dimensions in total.

\begin{figure*}[t]
  \centering
  \includegraphics[width=0.92\textwidth]{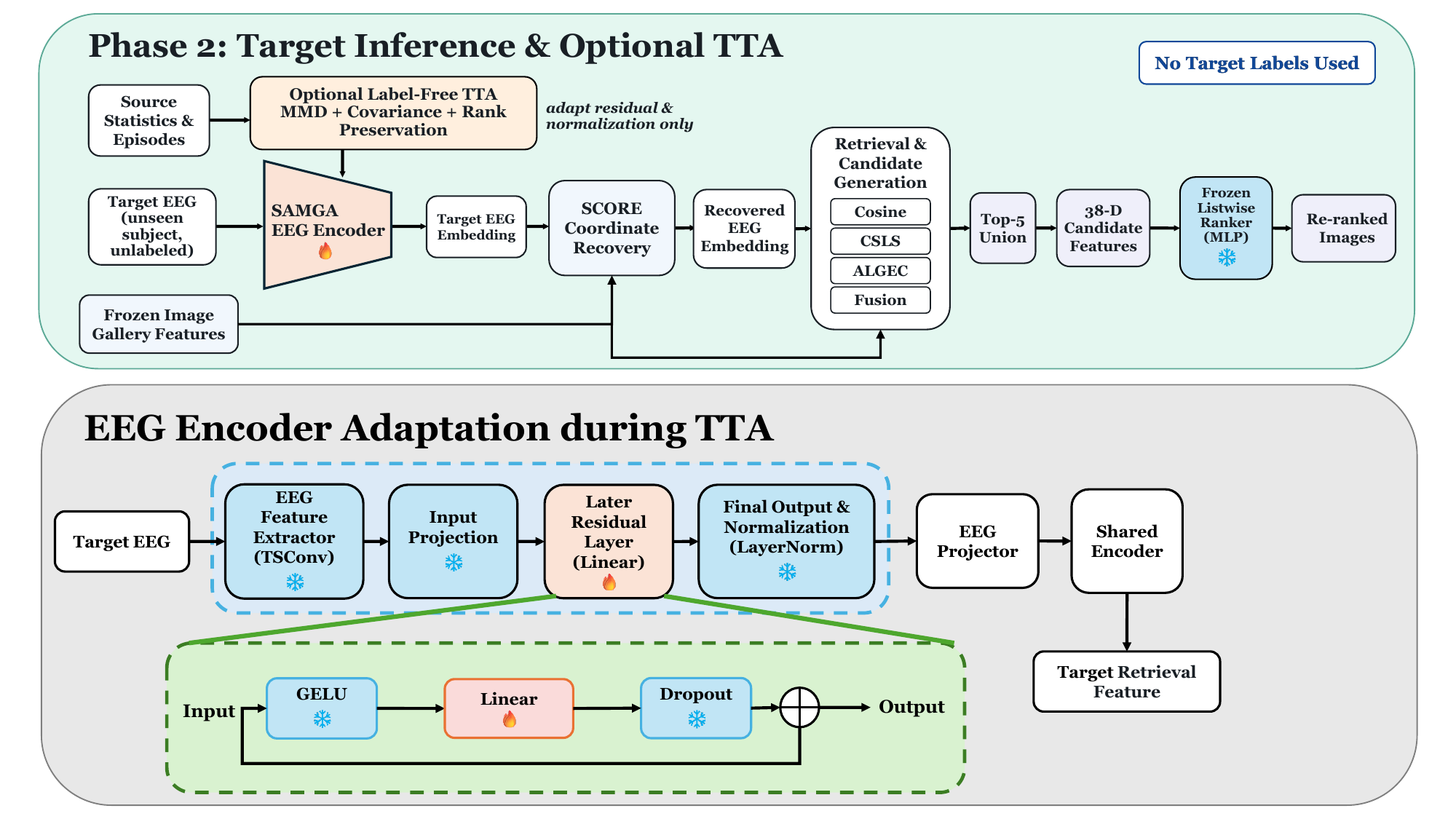}
  \caption{EEG encoder layers updated during Test-Time Adaptation (TTA) and the corresponding parameter-freezing configuration.}
  \label{fig:TTA_Phase}
\end{figure*}

\subsection{Ranker Training}

We employ a multilayer perceptron (MLP) as the Ranker, consisting of a 38-dimensional input layer, two hidden layers with 64 and 32 units, respectively, and a one-dimensional output layer.
To reduce overfitting to the training data of source subjects and promote generalization to unseen target subjects, nonlinear activation functions and Dropout \cite{srivastava2014dropout} are applied to the hidden layers.
The dropout rate is fixed at 0.1 to avoid excessive regularization that could impair ranking discrimination.
Given the 38-dimensional feature vector $\mathbf{x}_{qj}$ of candidate image $j$, the Ranker outputs a ranking score $\ell_{qj}=f_{\theta}(\mathbf{x}_{qj})$, where $f_{\theta}$ denotes the Ranker parameterized by $\theta$.

Although the Ranker independently computes a score for each candidate image, the entire candidate set $\mathcal{C}_q$ associated with the same query is treated as a single training unit.
Specifically, following the listwise learning-to-rank framework \cite{cao2007learning}, the Ranker outputs within each candidate set are converted into probabilities using softmax:

\[
P_{\theta}(j\mid q)
=
\frac{
\exp(\ell_{qj})
}{
\sum_{j'\in\mathcal{C}_q}
\exp(\ell_{qj'})
}.
\tag{10}
\]

Let $y_q$ denote the candidate ID of the correct image.
The Listwise Cross-Entropy Loss over the set of training queries $\mathcal{Q}$ generated from source subjects is defined as follows:

\[
\mathcal{L}_{\mathrm{rank}}
=
-\frac{1}{|\mathcal{Q}|}
\sum_{q\in\mathcal{Q}}
\log
P_{\theta}(y_q\mid q).
\tag{11}
\]

This objective encourages the Ranker to assign higher probabilities to correct images within their respective candidate sets.

Only data from source subjects are used to train the Ranker; neither data nor ground-truth labels from target subjects are used.
We employ AdamW \cite{loschilov2019adamw} for optimization, with a learning rate of $1.0\times10^{-3}$, weight decay of $1.0\times10^{-4}$, and 40 training epochs.

\subsection{Inference for Unseen Target Subjects}

Because source subjects are used to train the base model, their EEG features are already aligned with the image feature space, whereas unseen target subjects may exhibit feature-space misalignment.
Therefore, during inference for unseen target subjects, we first perform feature-space realignment as a preprocessing step and then reconstruct the retrieval rankings using the Ranker trained in the previous subsection.
The inference procedure is described below.

First, we apply SCORE \cite{cui2026score}-based orthogonal feature-space realignment to EEG features extracted from unseen target subjects to correct their spatial misalignment with the image gallery features.
This realignment does not use ground-truth labels from target subjects.
Next, we compute four retrieval scores, namely Cosine, CSLS, ALGEC, and Fusion, from the aligned EEG features and image gallery features, as defined in Eqs.~(1)--(9).
A candidate set is constructed from the union of the Top-5 candidates retrieved by each method.
For each candidate, a 38-dimensional feature vector is constructed as summarized in Table~\ref{tab:ranker_features}.
Finally, the Ranker trained exclusively on source subjects computes a ranking score for each candidate, and the final retrieval ranking is determined by sorting these scores in descending order.

\subsection{Test-Time Adaptation}

As an additional experimental condition, we investigate Test-Time Adaptation (TTA) without using ground-truth labels from target subjects.
Figure~\ref{fig:TTA_Phase} illustrates the TTA procedure and the EEG encoder components updated during adaptation.
To reduce the feature distribution discrepancy between source and target subjects while preserving feature structures useful for reranking, we update only the residual and normalization layers within the projection block of the EEG encoder.

Specifically, we employ a distribution alignment loss based on Maximum Mean Discrepancy (MMD) \cite{gretton2012kernel} between source and unlabeled target feature sets, a covariance alignment loss that reduces differences in latent feature covariance structures \cite{sun2016deepcoral}, and a ranking preservation loss based on the frozen pretrained Ranker.
For the ranking preservation loss, retrieval episodes constructed from source subjects are re-encoded using the EEG encoder undergoing adaptation, and a Listwise Cross-Entropy loss is computed over the candidate ranking distributions produced by the corresponding frozen Ranker.
This objective is intended to mitigate degradation of feature representations during adaptation to target subjects and encourage the preservation of feature structures useful for reranking.

The total TTA loss is defined as follows:

\[
\begin{aligned}
\mathcal{L}_{\mathrm{TTA}}
&=
0.20\,\mathcal{L}_{\mathrm{MMD}}
\\
&\quad + 0.001\,\mathcal{L}_{\mathrm{cov}}
\\
&\quad + 0.001\,\mathcal{L}_{\mathrm{rank}}
\end{aligned}
\tag{12}
\]

Here, $\mathcal{L}_{\mathrm{MMD}}$ measures the distribution discrepancy between source and target features, $\mathcal{L}_{\mathrm{cov}}$ penalizes differences in latent feature covariance structures, and $\mathcal{L}_{\mathrm{rank}}$ denotes the ranking preservation loss based on the frozen Ranker.

After TTA, SCORE-based orthogonal feature-space realignment is performed, followed by reranking using the trained Ranker.
TTA is not an essential component of the proposed Ranker but is treated as an additional experimental condition to evaluate the effect of unlabeled target-subject adaptation.

\section{Experiments}

In this section, we evaluate the effectiveness of the proposed Ranker trained in a supervised manner using only source subjects.
We first describe the dataset, cross-subject evaluation protocol, baseline methods, and evaluation metrics.
We then compare retrieval performance on unseen target subjects and analyze the factors contributing to reranking improvements through changes in retrieval correctness and candidate rankings.
Furthermore, we investigate the importance of different ranking signals through ablation studies of the 38-dimensional input features.
Finally, we evaluate the additional effect of combining the proposed method with Test-Time Adaptation (TTA) without using target-subject ground-truth labels.

\begin{table*}[t]
\centering
\caption{Subject-wise results for cross-subject EEG-to-image retrieval with and without TTA.}
\label{tab:main_results}
\footnotesize
\setlength{\tabcolsep}{4pt}
\renewcommand{\arraystretch}{1.12}
\resizebox{\textwidth}{!}{%
\begin{tabular}{llccccccccccc}
\toprule
\multicolumn{13}{c}{\textbf{Without TTA: Orthogonal feature-space realignment only}} \\
\midrule
Method & Metric & Sub1 & Sub2 & Sub3 & Sub4 & Sub5 & Sub6 & Sub7 & Sub8 & Sub9 & Sub10 & Avg. \\
\midrule
\multirow{2}{*}{SAMGA (baseline) \cite{jiang2026subject}}
 & Top-1 & 33.50 & 27.00 & 24.75 & 15.00 & 22.50 & 37.50 & 25.75 & 30.00 & 17.50 & 38.00 & 27.15 \\
 & Top-5 & 68.25 & 57.75 & 59.50 & 42.00 & 59.75 & 68.00 & 59.25 & 68.00 & 42.25 & 72.00 & 59.68 \\
\addlinespace[2pt]
\multirow{2}{*}{SCORE$^*$ + CSLS}
 & Top-1 & 51.75 & 54.25 & 42.75 & 32.75 & 45.50 & 59.75 & 43.00 & 45.25 & 30.00 & 61.00 & 46.60 \\
 & Top-5 & 80.75 & 86.50 & 79.50 & 66.75 & 84.00 & 89.00 & 73.25 & 79.50 & 62.00 & 91.50 & 79.28 \\
\addlinespace[2pt]
\multirow{2}{*}{SCORE$^*$ + CSLS-only Ranker (8D)}
 & Top-1 & 51.50 & 54.25 & 42.75 & 32.50 & 45.50 & 60.00 & 43.00 & 45.25 & 30.00 & 61.50 & 46.63 \\
 & Top-5 & 80.50 & 86.50 & 79.50 & 66.75 & 84.25 & 89.00 & 73.00 & 79.25 & 62.00 & 91.50 & 79.23 \\
\addlinespace[2pt]
\rowcolor{green!12}
 & Top-1 & 61.00 & 63.25 & 53.75 & 44.75 & 62.50 & 70.75 & 56.00 & 57.25 & 41.25 & 71.50 & \textbf{58.20} \\
\rowcolor{green!12}
\multirow{-2}{*}{\textbf{SCORE$^*$ + Ours Ranker (RK-38)}}
 & Top-5 & 85.50 & 88.25 & 83.25 & 72.00 & 86.25 & 91.50 & 78.00 & 83.75 & 67.50 & 91.25 & \textbf{82.73} \\
\midrule
\multicolumn{13}{c}{\textbf{With TTA: Orthogonal feature-space realignment after TTA}} \\
\midrule
Method & Metric & Sub1 & Sub2 & Sub3 & Sub4 & Sub5 & Sub6 & Sub7 & Sub8 & Sub9 & Sub10 & Avg. \\
\midrule
\multirow{2}{*}{SAMGA (baseline) \cite{jiang2026subject}}
 & Top-1 & 33.50 & 27.00 & 24.75 & 15.00 & 22.50 & 37.50 & 25.75 & 30.00 & 17.50 & 38.00 & 27.15 \\
 & Top-5 & 68.25 & 57.75 & 59.50 & 42.00 & 59.75 & 68.00 & 59.25 & 68.00 & 42.25 & 72.00 & 59.68 \\
\addlinespace[2pt]
\multirow{2}{*}{SCORE$^*$ + CSLS}
 & Top-1 & 50.75 & 55.25 & 49.00 & 36.50 & 47.25 & 58.75 & 49.00 & 45.50 & 33.50 & 63.50 & 48.90 \\
 & Top-5 & 80.75 & 85.50 & 81.50 & 70.75 & 82.75 & 89.25 & 74.75 & 79.75 & 65.75 & 91.25 & 80.20 \\
\addlinespace[2pt]
\multirow{2}{*}{SCORE$^*$ + CSLS-only Ranker (8D)}
 & Top-1 & 50.75 & 55.00 & 48.50 & 36.50 & 47.50 & 59.25 & 48.75 & 45.75 & 33.00 & 63.50 & 48.85 \\
 & Top-5 & 80.75 & 85.50 & 81.50 & 70.25 & 82.75 & 89.25 & 75.00 & 79.25 & 65.50 & 91.25 & 80.10 \\
\addlinespace[2pt]
\rowcolor{green!12}
 & Top-1 & 62.25 & 64.50 & 59.75 & 46.25 & 64.50 & 70.75 & 56.50 & 54.75 & 44.00 & 72.75 & \textbf{59.60} \\
\rowcolor{green!12}
\multirow{-2}{*}{\textbf{SCORE$^*$ + Ours Ranker (RK-38)}}
 & Top-5 & 85.25 & 88.50 & 85.75 & 76.50 & 85.75 & 91.75 & 78.75 & 82.25 & 71.75 & 93.00 & \textbf{83.92} \\
\bottomrule
\end{tabular}%
}\\[4pt]
\parbox{\textwidth}{%
\raggedright\footnotesize
$^*$ Since the official implementation is not publicly available, the results are based on our reproduction following the description in the original paper \cite{cui2026score}.
For the CSLS condition with TTA, the CSLS-only Ranker was used for the ranking preservation loss during TTA.
}
\end{table*}

\begin{table}[t]
\centering
\caption[Average retrieval accuracy and MRR without TTA]{Average retrieval accuracy and MRR without TTA.}
\label{tab:main_results_ave}
\small
\setlength{\tabcolsep}{4pt}
\renewcommand{\arraystretch}{1.15}
\resizebox{\columnwidth}{!}{%
\begin{tabular}{lccc}
\toprule
Method & Top-1 [\%] & Top-5 [\%] & MRR \\
\midrule
SCORE$^*$ + CSLS & 46.60 & 79.28 & 0.6121 \\
SCORE$^*$ + CSLS-only Ranker & 46.63 & 79.23 & 0.6122 \\
\textbf{SCORE$^*$ + Ours Ranker} & \textbf{58.20} & \textbf{82.73} & \textbf{0.6962} \\
\bottomrule
\end{tabular}%
}
\vspace{3pt}
\parbox{\columnwidth}{%
\raggedright\footnotesize
$^*$ Results obtained using our reproduction based on the description in the original paper \cite{cui2026score}.
}
\end{table}

\begin{table}[t]
\centering
\caption[Average retrieval accuracy and MRR after TTA]{Average retrieval accuracy and MRR after TTA and orthogonal feature-space realignment.}
\label{tab:TTA_results_ave}
\small
\setlength{\tabcolsep}{4pt}
\renewcommand{\arraystretch}{1.15}
\resizebox{\columnwidth}{!}{%
\begin{tabular}{lccc}
\toprule
Method & Top-1 [\%] & Top-5 [\%] & MRR \\
\midrule
TTA + SCORE$^*$ + CSLS & 48.90 & 80.20 & 0.6297 \\
TTA + SCORE$^*$ + CSLS-only Ranker & 48.85 & 80.10 & 0.6292 \\
\textbf{TTA + SCORE$^*$ + Ours Ranker} & \textbf{59.60} & \textbf{83.92} & \textbf{0.7086} \\
\bottomrule
\end{tabular}%
}
\vspace{3pt}
\parbox{\columnwidth}{%
\raggedright\footnotesize
$^*$ Results obtained using our reproduction based on the description in the original paper \cite{cui2026score}.
For the CSLS condition, the CSLS-only Ranker was used for the ranking preservation loss during TTA.
}
\end{table}

\subsection{Dataset and Evaluation Protocol}

We use the THINGS-EEG2 dataset \cite{gifford2022things,gifford2026thingseeg2} for evaluation.
To assess cross-subject generalization, we adopt a Leave-One-Subject-Out (LOSO) evaluation protocol.
In each evaluation, one of the 10 subjects is designated as an unseen target subject, while the remaining nine subjects are used as source subjects to train the base model and the Ranker.
By rotating the target subject, we evaluate retrieval performance across all 10 subjects.
In addition, we use two different random seeds for training the base model, resulting in a total of 20 subject-wise evaluations for each experimental condition.

For each target subject, evaluation is performed using 200 EEG queries and a gallery of 200 images.
The Ranker is trained in a supervised manner using only retrieval results and ground-truth labels from source subjects.
Ground-truth labels from target subjects are not used for training the base model or Ranker, feature-space realignment, TTA, or reranking, and are used exclusively to compute the final retrieval metrics.
Therefore, this evaluation investigates whether ranking rules learned from source subjects can be transferred to unseen target subjects without requiring additional labeled data from those subjects.

\subsection{Comparison Methods}

To evaluate the effectiveness of the proposed method, we compare retrieval and reranking methods applied after feature-space realignment.
We use SAMGA (baseline) \cite{jiang2026subject} as the base model and evaluate Cross-domain Similarity Local Scaling (CSLS) \cite{conneau2017word} as a retrieval method after feature-space realignment.
To distinguish the effect of introducing a trainable Ranker from the effect of integrating multiple retrieval signals, we also construct a CSLS-only Ranker trained exclusively on features derived from CSLS.

The proposed method uses ranking information and relative candidate-set information derived from four retrieval methods, namely Cosine, CSLS, ALGEC, and Fusion.
The Ranker is trained to assign higher rankings to the correct images of source subjects.
During inference, the trained Ranker is applied to candidate sets generated from unseen target subjects.
To investigate the additional effect of TTA, we compare a setting in which feature-space realignment and reranking are performed without TTA against a setting in which they are performed after TTA.
Because the official implementation of SCORE \cite{cui2026score} was not publicly available at the time of writing, we developed our own reproduction based on the description in the original paper, including the SAMGA \cite{jiang2026subject} encoder and the orthogonal feature-space realignment procedure.
All baseline and proposed reranking methods use outputs from the same reproduced implementation as common inputs, ensuring a consistent comparison among reranking methods.

Furthermore, to distinguish the effect of using multiple retrieval methods from that of learning to integrate their information, we compare the proposed method with non-learned retrieval fusion approaches.
These include Vote-4, which combines rankings from four retrieval methods through majority voting; MeanRank-4, which uses mean ranks; Reciprocal Rank Fusion (RRF-4), which combines reciprocal ranks; and ZFusion-3, which integrates normalized retrieval scores.

\subsection{Evaluation Metrics}

We evaluate retrieval performance using Top-1 Accuracy, Top-5 Accuracy, and Mean Reciprocal Rank (MRR).
Top-$k$ Accuracy is defined as the proportion of EEG queries for which the correct image appears among the top $k$ retrieved results.
Top-1 Accuracy measures the proportion of queries for which the highest-ranked image is correct, while Top-5 Accuracy measures the proportion of queries for which the correct image is included among the top five results.
MRR is the average reciprocal rank of the correct image across EEG queries and is defined as follows:

\begin{equation}
\mathrm{MRR} = \frac{1}{N} \sum_{i=1}^{N} \frac{1}{r_i}.
\tag{13}
\end{equation}

Here, $N$ denotes the number of EEG queries evaluated, and $r_i$ represents the rank of the correct image for the $i$-th query.
A higher MRR indicates that correct images tend to appear at higher positions in the retrieval rankings.
For each metric, we compute the performance for each target subject and report the average over 20 evaluations, corresponding to 10 subjects and two random seeds.

\subsection{Experimental Results}

Tables~\ref{tab:main_results} and \ref{tab:main_results_ave} present the retrieval performance without TTA.
The standard configuration of the proposed method employs a Ranker with 38-dimensional input features (RK-38).
Applying SCORE-based feature-space realignment and CSLS substantially improves retrieval accuracy over the SAMGA baseline.
This result indicates that realigning the correspondence between EEG and image features across subjects provides an effective foundation for retrieval on unseen subjects.
However, even after applying SCORE and CSLS, some queries still fail to retrieve the correct image at the highest rank.

In contrast, the proposed Ranker achieves higher Top-1 Accuracy, Top-5 Accuracy, and MRR than CSLS.
Notably, the improvement in Top-1 Accuracy is larger than that in Top-5 Accuracy.
This trend suggests that the proposed Ranker improves both Top-1 and Top-5 retrieval accuracy by promoting correct images to higher ranks within the candidate set, rather than by modifying the candidate generation process.

Furthermore, while the CSLS-only Ranker provides only limited improvement over CSLS, the proposed Ranker increases Top-1 Accuracy from 46.60\% to 58.20\%.
The CSLS-only Ranker achieves a Top-1 Accuracy of 46.63\%, indicating that learning from a single retrieval signal is insufficient to match the performance of the proposed Ranker.
These results support the effectiveness of integrating candidate-specific scores and ranking information obtained from multiple retrieval methods.

\begin{table}[t]
\centering
\caption{Comparison of non-learned retrieval fusion methods and the learned Ranker (without TTA, averaged over two seeds and 10 subjects).}
\label{tab:nonlearned_fusion}
\small
\setlength{\tabcolsep}{4pt}
\renewcommand{\arraystretch}{1.15}
\resizebox{\columnwidth}{!}{%
\begin{tabular}{lccc}
\toprule
Method & Top-1 [\%] & Top-5 [\%] & MRR \\
\midrule
Vote-4 & 45.35 & 78.95 & 0.5991 \\
MeanRank-4 & 45.45 & 78.00 & 0.6008 \\
RRF-4 & 45.40 & 78.03 & 0.6014 \\
ZFusion-3 & 44.50 & 77.80 & 0.5947 \\
\midrule
CSLS & 46.60 & 79.28 & 0.6121 \\
CSLS-only Ranker (8D) & 46.63 & 79.23 & 0.6122 \\
\rowcolor{green!12}
\textbf{Ours (RK-38)} &
\textbf{58.20} & \textbf{82.73} & \textbf{0.6962} \\
\bottomrule
\end{tabular}%
}
\end{table}

We next compare the proposed method with non-learned retrieval fusion methods, as shown in Table~\ref{tab:nonlearned_fusion}.
The Top-1 Accuracy of these methods ranges from 44.50\% to 45.45\%, and none outperforms CSLS alone.
In contrast, the proposed Ranker achieves 58.20\%, exceeding MeanRank-4, the best-performing non-learned fusion method, by 12.75 percentage points.
These results indicate that simply aggregating rankings or scores from multiple retrieval methods using fixed rules provides limited improvements in retrieval accuracy.
The proposed Ranker instead learns ranking rules from combinations of query-level statistics and candidate-specific score and ranking information using ground-truth labels from source subjects.
This learned integration may contribute to improved retrieval accuracy for unseen target subjects.

\begin{figure*}[t]
  \centering
  \includegraphics[width=0.72\textwidth]
    {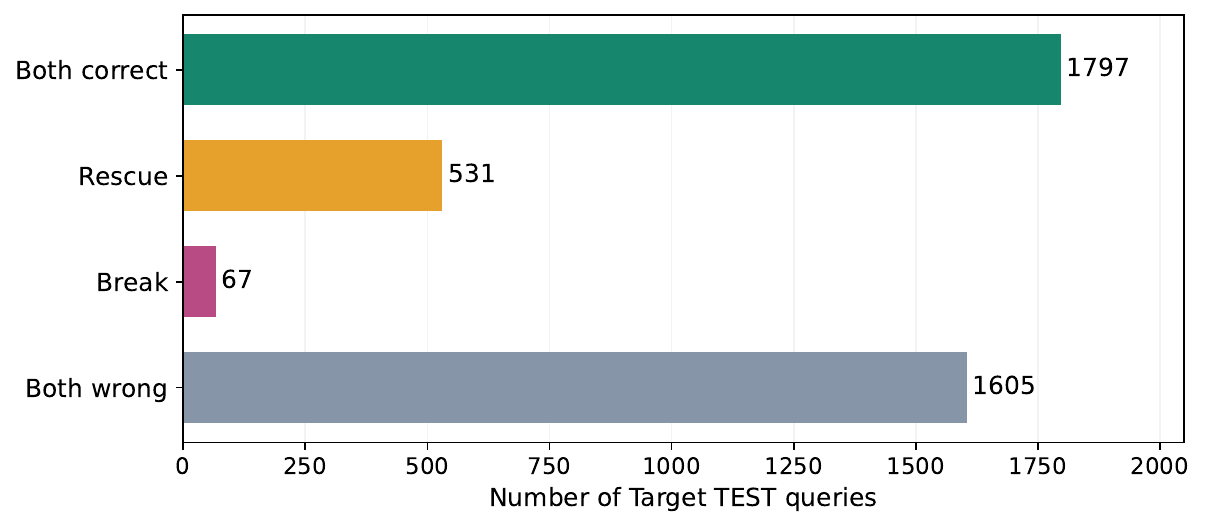}
  \caption{Top-1 correctness transitions between CSLS and RK-38.}
  \label{fig:correctness_transitions}
\end{figure*}

\begin{figure*}[t]
  \centering
  \includegraphics[width=0.65\textwidth]
    {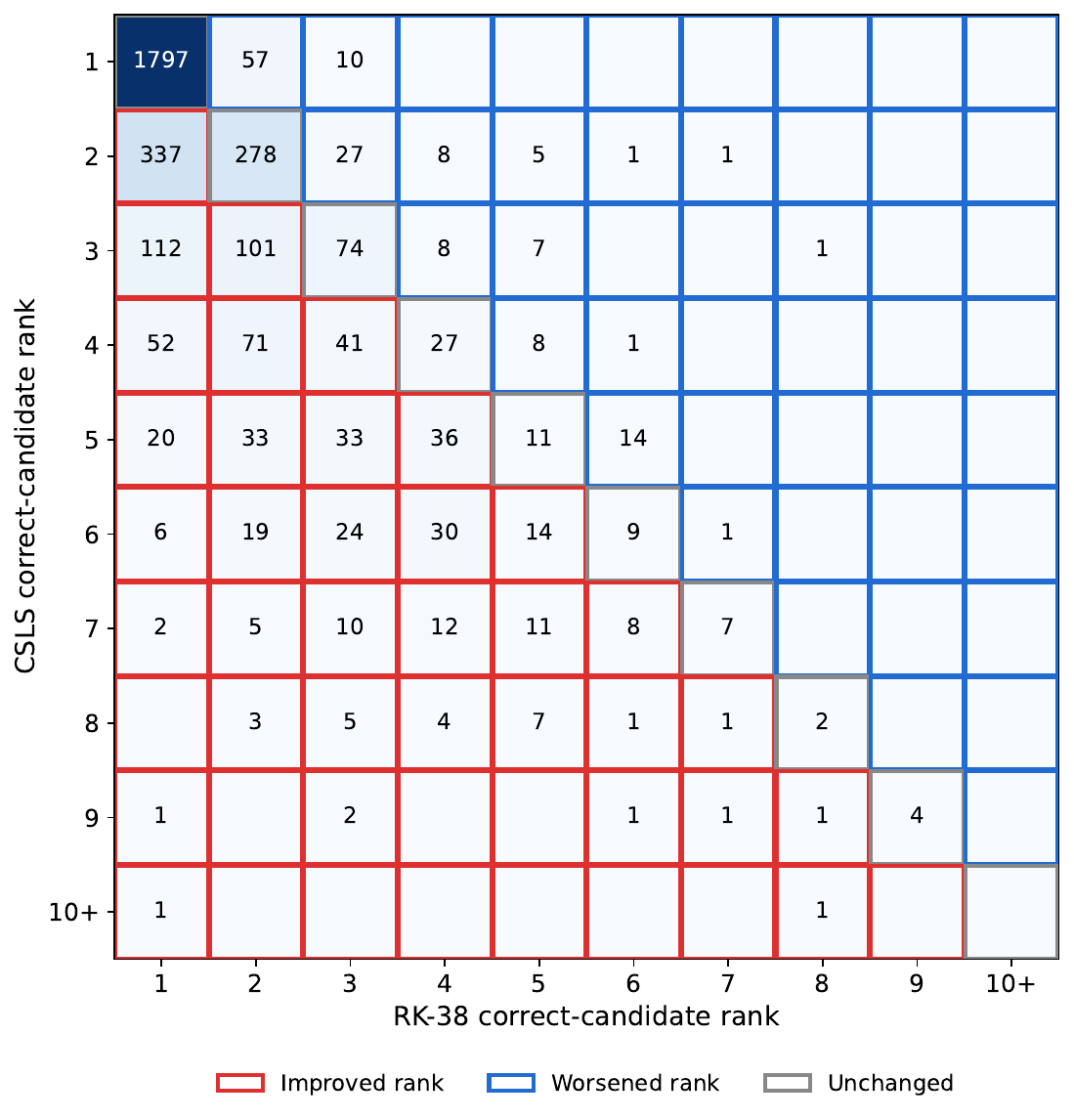}
  \caption{
    Transitions in the rank of the correct candidate between CSLS and RK-38
    (without TTA, two seeds, 10 subjects).
    The vertical axis represents the correct candidate rank under CSLS,
    while the horizontal axis represents the rank under RK-38.
    Red outlines indicate rank improvements, blue outlines indicate rank degradations,
    and gray outlines indicate unchanged ranks.
    Ranks of 10 or worse are grouped into the 10+ category.
  }
  \label{fig:rank_transitions}
\end{figure*}

To investigate the factors contributing to the retrieval improvements achieved by the proposed Ranker, we analyze Top-1 correctness transitions and candidate rankings between CSLS and RK-38 under the setting without TTA.
Figure~\ref{fig:correctness_transitions} shows the Top-1 correctness transitions for a total of 4,000 queries across 10 subjects and two random seeds.
There are 531 rescue cases, in which CSLS retrieves an incorrect image while RK-38 retrieves the correct image, and 67 break cases, in which CSLS retrieves the correct image while RK-38 retrieves an incorrect image.
Since the number of rescue cases exceeds that of break cases, a net improvement of 464 queries is obtained.
These results indicate that although RK-38 degrades rankings for some queries, its overall effect of promoting correct images to the highest rank is dominant.

We further analyze the respective roles of candidate generation and reranking.
The correct image is included in the union of the Top-5 candidate sets from the four retrieval methods for 3,364 queries (84.10\%), while it is absent from the candidate set for the remaining 636 queries.
The latter cases cannot be correctly retrieved through reranking within the candidate set alone.
Therefore, improving retrieval performance requires both retrieving the correct image during candidate generation and appropriately ranking the retrieved candidates.

Figure~\ref{fig:rank_transitions} illustrates transitions in the rank of the correct image between CSLS and RK-38 for the 3,364 queries whose correct images are included in the candidate set.
The ranks of both methods are computed within the same union of candidate sets.
RK-38 ranks the correct image first in 2,328 of these queries.
Furthermore, many cases are observed in which RK-38 promotes a correct image ranked second or lower by CSLS to the highest rank.
These findings suggest that the improvement in Top-1 Accuracy achieved by the proposed method is primarily attributable to correcting the rankings within the candidate set.

\subsection{Analysis of Input Features and MLP Outputs}

To investigate the information used by the proposed Ranker to determine candidate image rankings, we analyze the 38-dimensional input features and the outputs of the trained MLP.
We focus on queries whose correct images are included in the candidate set and compare the correct candidate with the incorrect candidate assigned the highest score by the MLP, referred to as the Hard Negative.
The RK-38 input consists of 22 query-level features and 16 score/rank features.
Since query-level features are shared by all candidates within the same query, their mean absolute difference between the two candidates is zero.
In contrast, the mean absolute differences in score/rank features are 0.781 for Rescue, 0.612 for Break, 0.784 for Both correct, and 1.044 for Both wrong.
Notably, substantial feature differences are observed even in Both wrong cases, where the correct image is included in the candidate set but is not ranked first.
This result indicates that large differences between candidate features alone do not guarantee that the correct candidate will be selected at the highest rank.

Next, we analyze the score margin between the correct candidate and the Hard Negative, defined as the MLP score of the correct candidate minus that of the Hard Negative.
The mean margins are +1.264 for Rescue, -0.484 for Break, +3.533 for Both correct, and -1.739 for Both wrong.
Positive margins are observed in Rescue cases, whereas negative margins are observed in cases where reranking fails.
However, because the Hard Negative is defined as the incorrect candidate with the highest MLP score, the sign of the margin corresponds by definition to Top-1 correctness within the candidate set.
Therefore, the magnitude of the margin, rather than its sign alone, should be the focus of the analysis.

Furthermore, we compare the Top-1 predictions obtained directly from the MLP outputs with the final Top-1 retrieval results within the candidate set.
The predictions agree for all 4,000 queries.
This confirms that the observed changes in candidate rankings are reproduced by the scores output by the trained MLP.

Overall, these findings indicate that the proposed Ranker does not directly transform the 512-dimensional EEG and image feature space.
Instead, it determines candidate image rankings by combining query-level features and candidate-specific score/rank features obtained from multiple retrieval methods.

\begin{table}[t]
\centering
\caption{Ablation of retrieval information sources (without TTA, fixed candidate sets, averaged over two seeds and 10 subjects).}
\label{tab:retriever_source_ablation}
\small
\setlength{\tabcolsep}{4pt}
\renewcommand{\arraystretch}{1.15}
\resizebox{\columnwidth}{!}{%
\begin{tabular}{lccc}
\toprule
Input Retrieval Information & Top-1 [\%] & Top-5 [\%] & MRR \\
\midrule
Cosine only & 39.05 & 71.78 & 0.5420 \\
Cosine + CSLS & 49.05 & 80.35 & 0.6314 \\
Cosine + ALGEC & 44.02 & 77.25 & 0.5875 \\
\textbf{Full RK-38} & \textbf{58.20} & \textbf{82.73} & \textbf{0.6962} \\
\bottomrule
\end{tabular}%
}
\vspace{2pt}
\end{table}

\subsection{Analysis of Retrieval Information and Hubness}

We conduct an ablation study in which the union of the Top-5 candidate sets generated by the four retrieval methods is fixed, while the retrieval information provided to the Ranker is restricted.
The results are presented in Table~\ref{tab:retriever_source_ablation}.
Compared with the setting using only Cosine information, adding either CSLS or ALGEC information improves retrieval performance.
In particular, the 18-dimensional configuration combining Cosine and CSLS achieves the highest accuracy among the configurations using two retrieval methods.
Meanwhile, the Full RK-38, which integrates query-level statistics and candidate-level score/rank information from all four retrieval methods, outperforms all restricted configurations.
These results suggest that combining information from multiple retrieval methods, rather than relying on a single method or a subset of methods, can be beneficial for ranking candidates from unseen target subjects.

Next, we evaluate the concentration of Top-1 retrieval results on particular images using the Gini coefficient computed from the number of times each image is selected.
The Gini coefficients for Cosine, CSLS, and RK-38 are 0.6183, 0.5008, and 0.4154, respectively, with RK-38 achieving the lowest value.
This indicates that Top-1 retrieval results produced by RK-38 are less concentrated on a small subset of images than those produced by Cosine or CSLS.

To further examine the relationship between hubness and ranking improvements, we analyze the Rescue rate for 1,500 queries in which CSLS retrieves an incorrect image while the correct image is included in the candidate set.
We define the hub degree of each image as the number of times it appears among the Top-5 candidates in Cosine retrieval.
Using the third quartile of the hub-degree distribution within each evaluation fold as a threshold, we divide the incorrect images selected by CSLS into high-hub and low-hub groups.

In the high-hub group, RK-38 corrects 322 out of 823 queries (39.13\%), whereas in the low-hub group, it corrects 209 out of 677 queries (30.87\%).
The Rescue rate is 8.26 percentage points higher in the high-hub group than in the low-hub group.

These analyses show that the proposed Ranker achieves improved retrieval performance by learning to integrate multiple retrieval signals, including scores and ranking information from hubness-aware retrieval methods, using source-subject data.
Furthermore, compared with CSLS, RK-38 exhibits lower concentration in Top-1 retrieval results and a higher Rescue rate for queries involving high-hub incorrect candidates.
These observations suggest that integrating query-level statistics and candidate-level score/rank information from multiple retrieval methods may help mitigate ranking biases associated with hubness.

\subsection{Input Feature Group Ablation}

We conduct an ablation study by dividing the 38-dimensional input features of the proposed Ranker (RK-38) into two groups: 22 query-level features and 16 candidate-level score/rank features.
Each feature group is removed separately, and the Ranker is retrained under the corresponding configuration.
The evaluation is performed without TTA, using SCORE-based feature-space realignment, across 10 subjects and two random seeds.
The results are presented in Table~\ref{tab:rk38_ablation}.

Removing the query-level features results in a 16-dimensional configuration, reducing Top-1 Accuracy by 9.00 percentage points compared with the Full RK-38.
In contrast, removing the score/rank features results in a 22-dimensional configuration, reducing the final Top-1 Accuracy by 11.05 percentage points.
These results show that the configuration combining both feature groups achieves higher retrieval accuracy than either restricted configuration.
However, because query-level features are shared by all candidate images within the same query, a Ranker using only query-level features cannot directly distinguish the relative priorities of candidates.
Indeed, the standalone candidate-level Top-1 Accuracy of the Ranker under the no-score-rank condition is only 12.62\%.
Since the final retrieval results under this condition include a fallback to fixed scores, the final Top-1 Accuracy of 47.15\% cannot be interpreted as the ranking discrimination ability of query-level features alone.

Meanwhile, the decrease in retrieval accuracy when query-level features are removed suggests that query-specific retrieval statistics may contribute to improved ranking performance when combined with candidate-level score/rank features.
Although query-level features do not directly distinguish candidates, their combination with candidate-specific scores and ranking information may enable ranking decisions that account for the retrieval characteristics of each query.

Overall, these findings suggest that candidate-level score/rank features provide the basis for distinguishing candidate images, while incorporating query-level features can further improve retrieval performance.
This result supports the potential benefit of reranking that considers query-specific retrieval characteristics rather than evaluating candidate scores and ranks using only fixed criteria.

\begin{table}[t]
\centering
\caption{Input feature group ablation of RK-38 (without TTA, averaged over two seeds and 10 subjects).}
\label{tab:rk38_ablation}
\small
\setlength{\tabcolsep}{4pt}
\renewcommand{\arraystretch}{1.15}
\begin{adjustbox}{max width=\columnwidth}
\begin{tabular}{lcccc}
\toprule
Configuration & Dim. & Top-1 [\%] & Top-5 [\%] & MRR \\
\midrule
\textbf{RK-38 (Full)} & 38 & \textbf{58.20} & \textbf{82.73} & \textbf{0.6962} \\
no-query & 16 & 49.20 & 80.40 & 0.6324 \\
no-score-rank$^\dagger$ & 22 & 47.15 & 79.50 & 0.6163 \\
\bottomrule
\end{tabular}
\end{adjustbox}

\vspace{3pt}
\parbox{\columnwidth}{%
\raggedright\footnotesize
$^\dagger$ The no-score-rank configuration uses only query-level features shared across candidates and therefore cannot distinguish candidates using the Ranker alone.
The reported values include fallback to fixed scores in the final retrieval results.
The standalone candidate-level Top-1 Accuracy of the Ranker is 12.62\%.
}
\end{table}

\subsection{Evaluation with Unlabeled Test-Time Adaptation}

We next evaluate the setting in which feature-space realignment and reranking are performed after unlabeled Test-Time Adaptation (TTA).
The results are presented in Tables~\ref{tab:main_results} and \ref{tab:TTA_results_ave}.

Applying TTA improves retrieval accuracy for both CSLS and the proposed Ranker.
With TTA, the proposed Ranker (RK-38) achieves a Top-1 Accuracy of 59.60\%, the highest average accuracy among the evaluated conditions.
It also outperforms the CSLS-only Ranker under the same TTA setting, indicating that the benefit of reranking with multiple retrieval signals is maintained.

TTA adapts feature representations without using ground-truth labels from target subjects, whereas the proposed Ranker adjusts the rankings within candidate sets generated after feature-space realignment.
Because these methods operate at different stages, opportunities for improving candidate rankings may remain even after TTA modifies the feature representations.

Indeed, the proposed Ranker substantially outperforms CSLS even without TTA, demonstrating that its effectiveness does not depend on applying TTA.
Meanwhile, combining the proposed Ranker with TTA further improves retrieval performance.
These results indicate that feature representation adaptation and candidate reranking can be used together and may contribute to retrieval improvements at different stages of the pipeline.

A practical advantage of the proposed method is that the Ranker trained on source subjects can be applied with or without TTA, without requiring ground-truth labels from target subjects.

\section{Conclusion}

In this paper, we proposed a reranking method based on a source-supervised Listwise Ranker to improve cross-subject EEG-to-image retrieval performance without using ground-truth labels from unseen target subjects.
After realigning EEG and image features through SCORE-based orthogonal transformation, the proposed method combines top-ranked candidates obtained from four retrieval methods and reconstructs their rankings using 38-dimensional features consisting of query-level information, retrieval scores, and ranking information.

In Leave-One-Subject-Out (LOSO) evaluations on the THINGS-EEG2 dataset, the proposed Ranker outperformed CSLS, the CSLS-only Ranker, and non-learned fusion methods that combine multiple retrieval methods using fixed rules in terms of Top-1 Accuracy, Top-5 Accuracy, and Mean Reciprocal Rank (MRR).

Furthermore, the analysis of correctness transitions and candidate rankings showed that the proposed Ranker corrected 531 queries that were incorrectly retrieved by CSLS, confirming its ability to promote correct images to higher ranks within existing candidate sets.
In addition, when comparing the raw outputs of the trained MLP with the final retrieval results within the same candidate sets, the Top-1 predictions based on the raw MLP outputs and final retrieval scores agreed for all 4,000 queries.
This confirms that the final rankings are determined by the learned MLP scores and is consistent with the observed improvements obtained using the ranking rules learned from source subjects.

The ablation study of the 38-dimensional input features showed that removing either query-level features or score/rank features reduced retrieval performance across both random seeds.
These results suggest that combining candidate-specific retrieval scores and ranking information with query-level information is beneficial for reranking on unseen subjects.

Future work will further investigate interactions among feature groups and the individual effects of hubness-related information.
We will also explore methods to address cases in which the correct image is missing during candidate generation and examine the applicability of the proposed approach to more diverse feature spaces.

\section*{LLM Usage Statement}

Microsoft Copilot assisted with code development and
with drafting and revising the initial manuscript.
The authors take responsibility for the final content,
including all scientific claims, experimental results,
and references.

\bibliographystyle{unsrt}
\bibliography{main}
\end{document}